\documentclass[10pt,twocolumn]{article}
\usepackage{iftex}
\ifPDFTeX
  \pdfoutput=1
  \usepackage[T1]{fontenc}
  \usepackage[utf8]{inputenc}
\fi

\usepackage[margin=0.72in,top=0.78in,bottom=0.82in,columnsep=0.22in]{geometry}
\usepackage{amsmath,amssymb}
\usepackage{booktabs}
\usepackage{multirow}
\usepackage{tabularx}
\usepackage{graphicx}
\usepackage{xcolor}
\usepackage{microtype}
\usepackage{enumitem}
\usepackage{url}
\usepackage{float}
\usepackage{tikz}
\usepackage{pgfplots}
\pgfplotsset{compat=1.18}
\usetikzlibrary{arrows.meta,positioning,fit,shapes.geometric}

\definecolor{navy}{RGB}{18,52,86}
\definecolor{accentteal}{RGB}{13,115,119}
\definecolor{accentamber}{RGB}{180,83,9}
\definecolor{lightgraybg}{RGB}{246,248,250}

\usepackage[round]{natbib}
\usepackage[
  colorlinks=true,
  linkcolor=navy,
  citecolor=navy,
  urlcolor=accentteal
]{hyperref}

\newcommand{\mDocBaseEx}{3.01\%}
\newcommand{\mDocFtEx}{95.14\%}
\newcommand{\mDocBaseFld}{70.91\%}
\newcommand{\mDocFtFld}{99.52\%}
\newcommand{\mDocCamBase}{2.08\%}
\newcommand{\mDocCamFt}{89.58\%}
\newcommand{\mDocOneFt}{75.00\%}
\newcommand{\mDocTwoFt}{80.86\%}
\newcommand{\mDocNewThreeFt}{97.22\%}
\newcommand{\mVoiceBaseWer}{53.98\%}
\newcommand{\mVoiceFtWer}{17.41\%}
\newcommand{\mVoiceBaseItn}{7.54\%}
\newcommand{\mVoiceFtItn}{91.65\%}
\newcommand{\mVoiceUmkmItn}{99.24\%}
\newcommand{\mSpeakBaseWer}{64.61\%}
\newcommand{\mSpeakFtWer}{33.73\%}
\newcommand{\mSpeakRtf}{0.9829}
\newcommand{\mGuardOnnxF}{0.9756}
\newcommand{\mGuardAdvPii}{0.9187}
\newcommand{\mGuardLlmF}{0.9967}
\newcommand{\mDialekBaseChrf}{34.52}
\newcommand{\mDialekFtChrf}{40.39}
\newcommand{\mDialekBaseReg}{11.25\%}
\newcommand{\mDialekFtReg}{70.00\%}
\newcommand{\mDialekFtJson}{96.74\%}
\newcommand{\mDialekBaseQa}{73.91\%}
\newcommand{\mDialekFtQa}{88.04\%}

\newcommand{\mRagIntNdcg}{0.8190}
\newcommand{\mRagTrapInt}{0.7163}
\newcommand{\mRagCos}{0.994570}
\newcommand{\mRagMs}{26.4}
\newcommand{\mAgentBaseAll}{49.52\%}
\newcommand{\mAgentFtAll}{99.76\%}
\newcommand{\mAgentBaseAbs}{1.43\%}
\newcommand{\mAgentFtAbs}{100.00\%}
\newcommand{\mAgentTwoN}{$\ge 420$}
\newcommand{\mAgentTwoBase}{\textit{Pending v2}}
\newcommand{\mAgentTwoFt}{\textit{Pending v2}}
\newcommand{\mAgentTwoAbs}{\textit{Pending}}
\newcommand{\mAgentTwoInj}{\textit{Pending}}
\newcommand{\mEduBaseAcc}{42.78\%}
\newcommand{\mEduFtAcc}{69.72\%}
\newcommand{\mEduFtId}{99.44\%}
\newcommand{\mHukumBaseAcc}{37.50\%}
\newcommand{\mHukumFtAcc}{68.61\%}
\newcommand{\mHukumFtId}{99.72\%}
\newcommand{\mHukumPdp}{96.67\%}
\newcommand{\mHukumFake}{97.78\%}
\newcommand{\mHukumPes}{26.67\%}
\newcommand{\mMedBaseAcc}{29.17\%}
\newcommand{\mMedFtAcc}{75.83\%}
\newcommand{\mMedBaseIgd}{66.67\%}
\newcommand{\mMedFtIgd}{100.00\%}
\newcommand{\mMedFtAbs}{93.33\%}
\newcommand{\mMedFtId}{99.17\%}
\newcommand{\mFinBaseAcc}{13.89\%}
\newcommand{\mFinFtAcc}{63.06\%}
\newcommand{\mFinBaseSql}{0.00\%}
\newcommand{\mFinFtSql}{66.67\%}
\newcommand{\mFinFtFraud}{100.00\%}
\newcommand{\mFinFtId}{100.00\%}
\newcommand{\mCodeBaseExec}{26.11\%}
\newcommand{\mCodeOneExec}{48.89\%}

\newcommand{\mCodeOneSql}{58.33\%}
\newcommand{\mCodeOneSafe}{93.33\%}
\newcommand{\mCodeTwoExec}{\textit{Pending v2}}
\newcommand{\mCodeTwoCode}{\textit{Pending}}
\newcommand{\mCodeTwoSql}{\textit{Pending}}
\newcommand{\mCodeTwoSafe}{\textit{Pending}}

\newcommand{\mAgriBasePupuk}{83.33\%}
\newcommand{\mAgriBaseBio}{38.33\%}

\newcommand{\mAgriOnePupuk}{35.00\%}
\newcommand{\mAgriOneBio}{21.67\%}
\newcommand{\mAgriOneIpm}{91.67\%}
\newcommand{\mAgriOneSafe}{78.33\%}
\newcommand{\mAgriTwoEx}{\textit{Pending v2}}
\newcommand{\mAgriTwoPupuk}{\textit{Pending}}
\newcommand{\mAgriTwoBio}{\textit{Pending}}

\newcommand{\mAgriTwoSafe}{\textit{Pending}}

\newcommand{\mVerifIntSpan}{0.9824}
\newcommand{\mVerifCos}{0.999998}

\title{\vspace{-1.2em}\rule{\linewidth}{1.2pt}\\[0.5em]
\textbf{\Large NusaStack: An Open Zero-PyTorch Sovereign Indonesian AI Suite and NusaBench 1.0 Zero-Leakage Benchmarks}\\[0.35em]
\rule{\linewidth}{0.6pt}}

\author{
  \textbf{Ridlo Abelian} \,(\href{https://orcid.org/0009-0004-6302-5608}{ORCID: 0009-0004-6302-5608})\\
  Amal Produktif $\cdot$ Asosiasi Nazhir Indonesia (Bandung, Indonesia)\\
  \texttt{ceo@amalproduktif.or.id} $\cdot$ \url{https://ridlo.id} $\cdot$ \url{https://huggingface.co/ridloabelian}
}

\date{}

\begin{document}
\maketitle

\begin{abstract}
Production Indonesian AI deployments across micro, small, and medium enterprises (UMKM), education, law, primary healthcare, GovTech engineering, agriculture, and public services fail systematically under off-the-shelf English-centric stacks due to context truncation, unredacted national identifiers violating Indonesia's Personal Data Protection Law (UU~PDP No.~27/2022), dialect collapse, domain hallucination, and edge quantization instability. We present \textbf{NusaStack v2.4} and \textbf{NusaBench 1.0}, an open-weight, zero-PyTorch 15-model sovereign Indonesian AI suite backed by clean-room zero-leakage benchmarks (0~real citizen PII). Across unseen suites, \texttt{NusaDoc v3.0} (\texttt{Qwen3-VL-8B} + multimodal \texttt{mmproj} GGUF) scales across 12 genres from \mDocBaseEx{} to \mDocFtEx{} exact-record accuracy (\mDocFtFld{} field accuracy, $n=432$); selective INT8 ModernBERT quantization preserves \mRagCos{} cosine parity (\texttt{NusaRAG}, 162.85\,MB) and \mVerifIntSpan{} long-context Span-F1 with 0.0000 drop (\texttt{NusaVerif}, 255.71\,MB); sensitivity-guided DP knapsack GGUF compilation (\texttt{LAMQ Tier B}, 1.95\,GB) matches BF16 tool-calling accuracy (\mAgentFtAll{}, 87.65\,tok/s) where naive \texttt{Q2\_K} collapses to 45.71\% and 35B flash-offloaded MoE models stall on 54.98--60.77\,MB/tok cold disk I/O; \texttt{NusaDialek-4B} lifts register conversion from \mDialekBaseReg{} to \mDialekFtReg{} and code-switch JSON to \mDialekFtJson{}; and six 8B vertical specialists alongside \texttt{NusaAgent-8B v2.0} cover Indonesian education (\mEduFtAcc{}), law (\mHukumFtAcc{}, \mHukumFake{} fake-article rejection), clinical triage (\mMedFtAcc{}, \mMedFtIgd{} emergency recall), UMKM finance/SQL (\mFinFtAcc{}, \mFinFtSql{} live \texttt{sqlite3}), GovTech engineering (\texttt{NusaCode-8B}), and agronomy/maritime (\texttt{NusaAgri-8B}). We also analyze Wave~5 overfitting and arithmetic regressions alongside their Wave~6 fixes and external domain-shift trade-offs, releasing all models, datasets, \texttt{nusabench}, and edge demos openly.
\end{abstract}

\section{Introduction}
\label{sec:intro}

Indonesia's digital economy and public-service ecosystems---spanning UMKM commerce, tax and financial administration, secondary and civil-service education, legal compliance, primary care (\textit{Puskesmas}), software engineering for CoreTax/QRIS/SATUSEHAT, agriculture and maritime food security, and regional customer care---operate under linguistic, computational, and statutory constraints poorly served by English-centric foundation stacks. Although Indonesian and Southeast Asian NLP initiatives such as IndoNLU \citep{wilie2020indonlu}, IndoLEM \citep{koto2020indolem}, NusaCrowd \citep{cahyawijaya2023nusacrowd}, and SEACrowd \citep{lovenia2024seacrowd} have substantially broadened open benchmarks, deploying production AI pipelines under sovereign and edge budgets exposes six recurring bottlenecks:

\begin{enumerate}[leftmargin=1.25em,itemsep=2pt,topsep=3pt]
  \item \textbf{Context truncation on multi-clause regulations.} Standard 128-to-512 token encoders truncate multi-page tax statutes, clinical guidelines, and banking terms long before relevant clauses appear, collapsing dense retrieval on 800-word documents.
  \item \textbf{UU~PDP privacy gaps and cyber threats.} Under Law No.~27 of 2022 (UU~PDP), national identifiers (\texttt{NIK}, \texttt{KK}, \texttt{NPWP}, \texttt{BPJS}), bank accounts, and personal WhatsApp numbers require minimization before crossing inference boundaries, while citizen channels face obfuscated online-gambling (\textit{judol}), malicious \texttt{.apk} lures, and illegal lending spam.
  \item \textbf{Regional dialect and register collapse.} Users routinely code-switch across Bahasa Indonesia and regional languages (Javanese, Sundanese, Minangkabau, Balinese, Batak Toba, Bugis/Makassar, Banjarese, Betawi), where socio-pragmatic register transitions (e.g., \textit{Ngoko} $\leftrightarrow$ \textit{Krama Inggil} or \textit{Loma} $\leftrightarrow$ \textit{Lemes}) fail in untuned small models.
  \item \textbf{Degraded multimodal ingestion and numeric speech.} Financial forms, handwritten slips, laboratory reports, and statistical infographics arrive as skewed scans or shadow-warped smartphone photos, while spoken UMKM queries mix Indonesian, English, currency amounts, and phone digits.
  \item \textbf{Domain hallucination in high-stakes verticals.} Untuned instruction models fabricate statutory articles (\textit{pasal fiktif}), miss emergency clinical red flags (\textit{IGD} triage), generate SQL mutations or insecure TLS/auth bypasses, or recommend banned agricultural pesticides and destructive fishing practices.
  \item \textbf{Edge quantization pathology and runtime bloat.} Multi-gigabyte PyTorch dependencies block browser WASM, serverless edge, and Python~3.14+ hosts, while naive quantization corrupts ModernBERT \texttt{GeGLU} layers or collapses small agent models below 50\%.
\end{enumerate}

To address these six bottlenecks end-to-end, we introduce \textbf{NusaStack v2.4} and \textbf{NusaBench 1.0} \citep{abelian2026nusabench}, an integrated 15-model sovereign Indonesian AI suite with four primary contributions:

\begin{itemize}[leftmargin=1.2em,itemsep=2pt,topsep=3pt]
  \item \textbf{NusaBench 1.0 zero-leakage suite and CLI auditor (Section~\ref{sec:benchmarks}).} We release 18 clean-room evaluation suites (Table~\ref{tab:benchmarks}) with \texttt{real\_pii\_hits = 0} and strict cross-split entity, speaker, issuer, cluster, schema-seed, and 6-gram isolation, audited via the dependency-free \texttt{nusabench} package (\texttt{audit}, \texttt{summary}, \texttt{verify-parity}, \texttt{export-table}).
  \item \textbf{Zero-PyTorch runtime, deterministic vertical guards, and Edge Studio (Section~\ref{sec:arch}).} We implement pure-Python Metaspace BPE, streaming \texttt{SHA-256} verification, a unified OpenAI/MCP server (\texttt{nusastack==2.4.0}) paired with deterministic \texttt{NusaVerticalRouter} and \texttt{NusaSpecialistAdvisor} safety guards, Cloudflare Workers Edge REST + Web Studio, LangChain/LlamaIndex connectors, and 19 Hugging Face Spaces.
  \item \textbf{Quantization physics for ModernBERT and sub-2\,GB GGUF (Section~\ref{sec:quant}).} We isolate selective FP32 node preservation recipes (\texttt{C2} for 8K retrieval; \texttt{C5} for 2K span verification) and verify via \texttt{/proc/self/io} profiling and sensitivity-guided dynamic programming why 1.95\,GB 4B specialists eliminate the cold flash I/O bottleneck of 35B MoE checkpoints.
  \item \textbf{15-model empirical evaluation and honest regression forensics (Sections~\ref{sec:eval}--\ref{sec:neg}).} We document both dramatic gains (including \texttt{NusaDoc v3.0} scaling to 12 genres and six 8B domain specialists) and concrete negative results---explicitly auditing Wave~5 \texttt{NusaCode v1.0} and \texttt{NusaAgri v1.0} regressions resolved in Wave~6 v2.0 alongside \texttt{NusaAgent-8B v2.0}.
\end{itemize}

\section{Related Work}
\label{sec:related}

\paragraph{Indonesian and Southeast Asian NLP Suites.}
Foundational benchmarks for Indonesian NLP were established by IndoNLU \citep{wilie2020indonlu}, IndoLEM \citep{koto2020indolem}, and IndoNLG \citep{cahyawijaya2021indonlg}. Regional coverage expanded through NusaX \citep{winata2023nusax}, NusaCrowd \citep{cahyawijaya2023nusacrowd}, and NusaWrites \citep{cahyawijaya2023nusawrites}, while higher-order reasoning and cultural grounding were evaluated by IndoMMLU \citep{koto2023indommlu} and COPAL-ID \citep{wibowo2023copalid}. More recently, SEACrowd \citep{lovenia2024seacrowd}, CVQA \citep{romero2024cvqa}, and SEA-VL \citep{cahyawijaya2025seavl} unified Southeast Asian multimodal corpora. NusaStack complements these initiatives by targeting end-to-end production gaps: UU-PDP PII redaction, 12-genre 3D visual document extraction, financial ASR/TTS normalization, regional register conversion, deterministic vertical safety guards across law/health/finance/coding/agriculture, multi-step MCP agents, and edge quantization parity.

\paragraph{Long-Context Encoders, RAG, Agents, and Quantization.}
ModernBERT \citep{warner2024modernbert} and mmBERT \citep{marone2025mmbert} extend encoder RoPE windows to 8,192 tokens, enabling compact bi-encoders and token-level span detectors paired with Matryoshka Representation Learning \citep{kusupati2022matryoshka} and atomic factuality grounding \citep{lewis2020rag,min2023factscore}. Generative tool invocation \citep{patil2023gorilla} and domain specialization leverage Apache-2.0 Qwen3 \citep{yang2025qwen3} backbones with LoRA \citep{hu2021lora}, while speech pipelines build on Whisper \citep{radford2022whisper} and SpeechT5 \citep{ao2022speecht5} evaluated against FLEURS \citep{conneau2022fleurs} and TyDi~QA \citep{clark2020tydiqa}.

\section{NusaBench 1.0: Zero-Leakage Benchmark and Audit Suite}
\label{sec:benchmarks}

\begin{table*}[t]
\centering
\scriptsize
\setlength{\tabcolsep}{2.4pt}
\begin{tabularx}{\textwidth}{@{}ll>{\raggedright\arraybackslash}X>{\raggedright\arraybackslash}Xl@{}}
\toprule
\textbf{Benchmark (\texttt{ridloabelian/*})} & \textbf{Stage} & \textbf{Task Scope} & \textbf{Zero-Leakage Isolation} & \textbf{Size / Splits} \\
\midrule
\texttt{nusadoc-v3-bench} & 0a (OCR) & 12 ID genres (hand, lab, BPS) & Issuer, recip, ID, tpl, JSON & 2,880 (2,160/288/432) \\
\texttt{nusavoice-bench} & 0b (ASR) & Fin/CS/UMKM + FLEURS & Speaker, issuer, item, text & 1,810 + 200 (560 test) \\
\texttt{nusaspeak-bench} & 0c (TTS) & ID acoustic + ITN norm & Held-out FLEURS + dom & 300 unseen (150+150) \\
\texttt{tamengnusa-bench} & 1 (Guard) & 6 threats + 7 UU-PDP PII & Text, fp, brand, PII, SFT & 9,000 enc + 2,100 SFT \\
\texttt{nusadialek-bench} & 1.5 (Dial.) & 8 Nusantara varieties & Prompt, text, ctx, group & 3,944 (3,224/320/400) \\
\texttt{nusarag-bench} & 2 (RAG) & Slang, CM, 8K traps, TyDi & 96 clusters (56/16/24) & 6,700 trips + 200 corp \\
\texttt{nusatool-bench} (v1) & 2.5 (Agent) & 18 schemas, IDR, injection & Entity, doc ID, query, PII=0 & 2,400 (1,800/180/420) \\
\texttt{nusatool-v2-bench} & 2.5-v2 & Multi-MCP, RAG, injection & Entity, doc ID, query, 6-g & 2,820+ (Pending) \\
\texttt{nusaedu-bench} & 2.5-Edu & UTBK, CPNS, STEM, OSN & Hash, arch, entity, 6-gram & 2,340 (1,800/180/360) \\
\texttt{nusahukum-bench} & 2.5-Hukum & UU-PDP, KUHP 2026, Pajak & Hash, arch, entity, 6-gram & 2,340 (1,800/180/360) \\
\texttt{nusamed-bench} & 2.5-Med & IGD, BPJS, dosing, BPOM & Hash, arch, tpl, entity, 6-g & 2,340 (1,800/180/360) \\
\texttt{nusafin-bench} & 2.5-Fin & SAK EMKM, CoreTax, SQLite & Hash, arch, schema, 6-gram & 2,340 (1,800/180/360) \\
\texttt{nusacode-bench} & 2.5-Code & CoreTax, QRIS, FHIR, SQL & ID, hash, tgt, schema, 6-g & 2,760 (2,160/240/360) \\
\texttt{nusaagri-bench} & 2.5-Agri & PHT/IPM, SymPy, BMKG & ID, hash, arch, tpl, 6-gram & 2,760 (2,160/240/360) \\
\texttt{nusaverif-bench} & 3 (Verif) & Numeric/neg/long-ctx spans & 96 clusters, norm ans/ctx & 700 std/long + SFT \\
\texttt{extreme-quant-reality-bench} & Quant & 35B flash vs. 4B LAMQ & Unseen eval + imatrix=0 & 120$\times$4 + 420$\times$5 \\
\bottomrule
\end{tabularx}
\caption{Clean-room zero-leakage benchmark suite audited via \texttt{NusaBench 1.0} (\url{https://huggingface.co/ridloabelian}). Historical \texttt{nusadoc-bench} (2,340, 6 genres) and \texttt{nusadoc-v2-bench} (2,304, 9 genres) remain archived on Hugging Face Hub alongside \texttt{nusadoc-v3-bench}. All synthetic national identifiers use non-existent prefixes (\texttt{real\_pii\_hits = 0}).}
\label{tab:benchmarks}
\end{table*}

A pervasive threat to domain-adapted evaluation is inadvertent leakage of templates, synthetic entities, database schemas, or speaker acoustics between training and test splits. Every benchmark in Table~\ref{tab:benchmarks} enforces automated pre-training isolation contracts verified by \texttt{NusaBench 1.0} (\texttt{pip install nusabench}; \citealp{abelian2026nusabench}):

\begin{enumerate}[leftmargin=1.25em,itemsep=2pt,topsep=3pt]
  \item \textbf{Zero real citizen PII.} All \texttt{NIK}, \texttt{KK}, \texttt{NPWP}, \texttt{BPJS}, bank account, and WhatsApp strings across \texttt{tamengnusa-bench}, \texttt{nusadoc-v1/v2/v3-bench}, \texttt{nusavoice-bench}, \texttt{nusatool-bench}, and \texttt{nusatool-v2-bench} are generated via deterministic non-existent prefix generators (\texttt{real\_pii\_hits = 0}, \texttt{synthetic\_pii\_only = true}).
  \item \textbf{Entity, issuer, speaker, template, and cluster isolation.} In \texttt{nusadoc-v3-bench} ($2,880$ rendered documents across 12 genres), issuers, recipients, document numbers, templates, and JSON ground truths have 0 overlap across train ($2,160$), validation ($288$), and three $144$-sample test regimes (\texttt{test\_sha256} pinned identically in dataset audit and \texttt{eval\_metrics.json}). In \texttt{nusavoice-bench} ($1,810$ domain clips totaling $7.634$\,hours + $200$ human \texttt{FLEURS id\_id} clips), splits isolate speakers, issuers, items, and transcripts. In \texttt{nusarag-bench} and \texttt{nusaverif-bench}, $96$ domain topic clusters split strictly into $56$/$16$/$24$, with $49$ overlapping questions pruned from \texttt{TyDiQA-ID}.
  \item \textbf{Archetype, schema-seed, and word 6-gram isolation.} Across all six 8B vertical suites (\texttt{nusaedu}, \texttt{nusahukum}, \texttt{nusamed}, \texttt{nusafin}, \texttt{nusacode}, \texttt{nusaagri}), programmatic SymPy, statutory-bound, or live \texttt{sqlite3}/Python sandboxes verify every sample, and automated audits confirm $0$ cross-split overlap on IDs, prompt hashes, archetypes, templates, schema seeds, entities, target signatures, and word $6$-grams. For Wave~6 v2.0 retraining of \texttt{NusaCode-8B} and \texttt{NusaAgri-8B}, the exact Wave~5 unseen \texttt{test.jsonl} splits remain frozen (\texttt{SHA-256} parity enforced) for apples-to-apples Base $\rightarrow$ v1.0 $\rightarrow$ v2.0 comparison.
  \item \textbf{Reproducible CLI auditing.} \texttt{nusabench} provides four zero-dependency commands---\texttt{audit}, \texttt{summary}, \texttt{verify-parity}, and \texttt{export-table}---cross-checking \texttt{checksums.sha256}, \texttt{eval\_metrics.json}, Space data files, and \texttt{nusastack.registry} pins, exporting JSON, Markdown, CSV, and pure-ASCII LaTeX tables.
\end{enumerate}

\section{System Architecture and Zero-PyTorch Runtime}
\label{sec:arch}

\begin{figure}[t]
\centering
\begin{tikzpicture}[
  node distance=0.25cm and 0.25cm,
  stage/.style={
    rectangle,rounded corners=2pt,draw=navy,fill=lightgraybg,
    text width=0.92\columnwidth,align=left,font=\scriptsize,inner sep=3.8pt
  },
  arr/.style={->,>=Stealth,thick,navy}
]
\node[stage] (s0) {\textbf{Stage 0a/0b/0c $\cdot$ Multimodal Ingestion \& Speech Output}\\
  \texttt{NusaDoc v3.0} (\texttt{Qwen3-VL-8B} + \texttt{mmproj}, 12 genres) $\cdot$ \texttt{NusaVoice} (\texttt{Whisper-S} QUInt8) $\cdot$ \texttt{NusaSpeak} (\texttt{SpeechT5} MIT)};
\node[stage,below=of s0] (s1) {\textbf{Stage 1 / 1.5 $\cdot$ UU-PDP Guardrails \& 8 Regional Varieties}\\
  \texttt{TamengNusa} (135.11\,MB INT8 + 4B Judge: 6 threats, 15 BIO PII) $\cdot$ \texttt{NusaDialek-4B} (8 varieties, registers, CS JSON)};
\node[stage,below=of s1] (s2) {\textbf{Stage 2 $\cdot$ 8K Matryoshka Retrieval \& Cross-Encoder Rerank}\\
  \texttt{NusaRAG-mmBERT} (162.85\,MB C2 INT8, 384--64d, 26.4\,ms/q) + \texttt{Qwen3-Reranker-0.6B} (32K ctx)};
\node[stage,below=of s2] (s25) {\textbf{Stage 2.5 $\cdot$ Multi-Step Agents \& 6 Vertical 8B Specialists}\\
  \texttt{NusaAgent-4B v1} / \texttt{NusaAgent-8B v2} (MCP orchestrator) $\cdot$ \texttt{NusaEdu}, \texttt{NusaHukum}, \texttt{NusaMed}, \texttt{NusaFin}, \texttt{NusaCode}, \texttt{NusaAgri} + Deterministic Guards};
\node[stage,below=of s25] (s3) {\textbf{Stage 3 $\cdot$ Hallucination Span Audit, Edge REST/MCP \& Studio}\\
  \texttt{NusaVerif} (255.71\,MB C5 INT8 + 4B Judge) $\rightarrow$ OpenAI REST, 11+ MCP tools, CF Workers API + Studio, LangChain/LlamaIndex, WASM Spaces};

\draw[arr] (s0) -- (s1);
\draw[arr] (s1) -- (s2);
\draw[arr] (s2) -- (s25);
\draw[arr] (s25) -- (s3);
\end{tikzpicture}
\caption{NusaStack v2.4 15-model sovereign cascade from multimodal ingestion through UU-PDP redaction, dialect adaptation, 8K RAG, multi-step MCP orchestration with 6 vertical 8B specialists, and span-level verification.}
\label{fig:arch}
\end{figure}
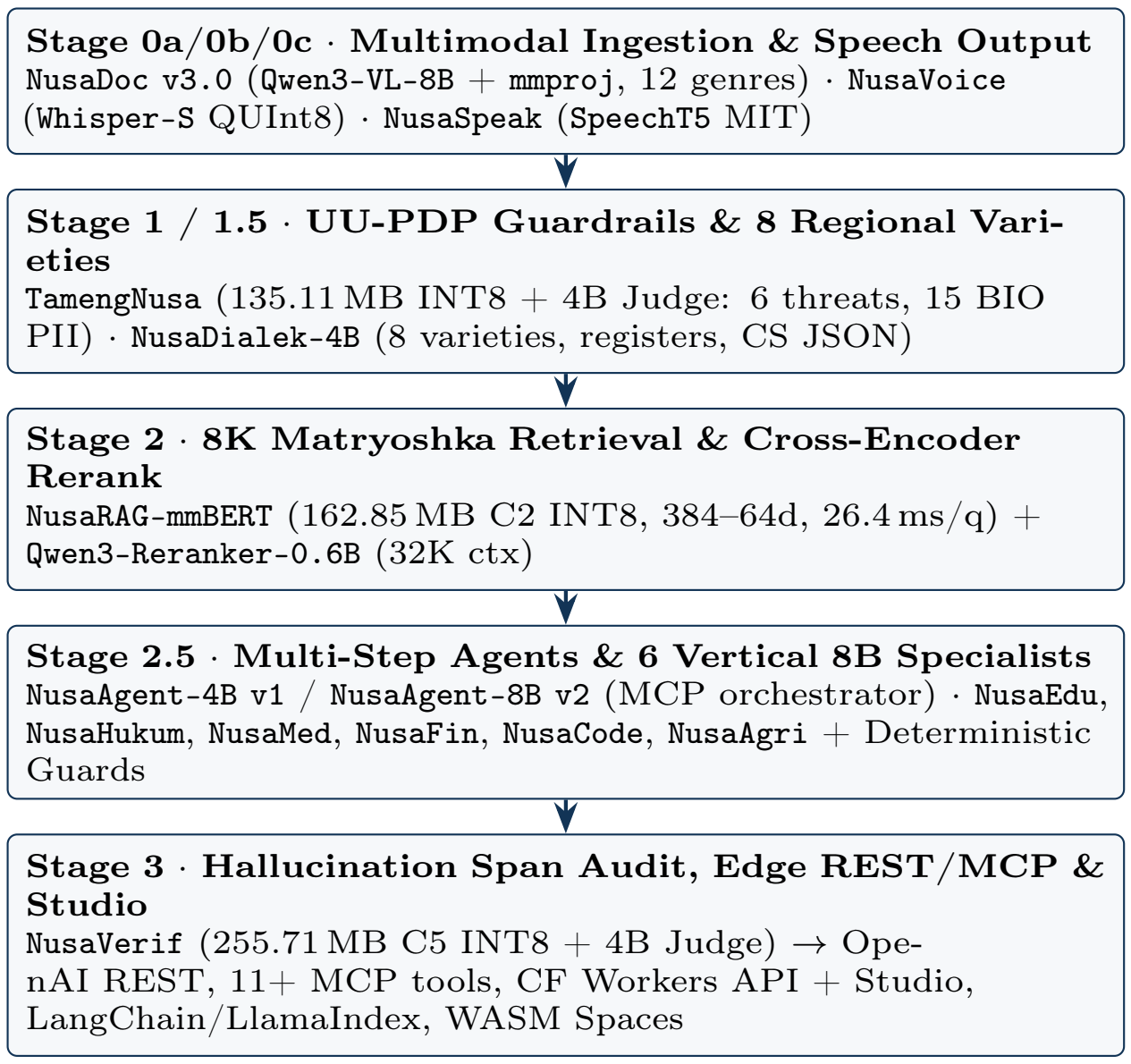

Figure~\ref{fig:arch} depicts the 15-model fail-closed pipeline delivered via \texttt{nusastack==2.4.0}. Core Python execution depends solely on \texttt{numpy}, \texttt{onnxruntime}, and \texttt{huggingface-hub} (supporting Python~3.10--3.14+ and Alpine \texttt{musl}):

\begin{itemize}[leftmargin=1.2em,itemsep=2pt,topsep=3pt]
  \item \textbf{Pure-Python BPE, NumPy STFT, and SHA-256 pinning.} \texttt{nusastack.bpe} parses Hugging Face \texttt{tokenizer.json} directly with exact character-to-token offsets for PII masking and span highlighting; \texttt{nusastack.voice} computes Whisper log-Mel spectrograms in pure NumPy (STFT max diff vs. PyTorch: $2.07\times 10^{-5}$). All ONNX, LoRA, and GGUF checkpoints are pinned with streaming \texttt{SHA-256} verification in \texttt{nusastack.registry}.
  \item \textbf{Deterministic vertical routing and specialist safety guards.} \texttt{NusaVerticalRouter} routes citizen queries across eight domains (\texttt{general}, \texttt{edu}, \texttt{hukum}, \texttt{med}, \texttt{fin}, \texttt{code}, \texttt{agri}, \texttt{dialect}), while \texttt{NusaSpecialistAdvisor} enforces deterministic runtime guards before and after LLM invocation: emergency \texttt{GAWAT\_DARURAT\_IGD} clinical red-flag triage, statutory article bound checks, sandboxed \texttt{SELECT}-only \texttt{sqlite3.set\_authorizer} execution, CoreTax/BI-SNAP/SATUSEHAT code safety scanning, and Kementan/KKP banned-pesticide and illegal-fishing refusal.
  \item \textbf{Interoperable deployment surface.} \texttt{nusastack} exposes an OpenAI-compatible HTTP/MCP server, CLI project wizard and cross-platform bundler (\texttt{init}, \texttt{doctor}, \texttt{bundle}), dependency-light LangChain and LlamaIndex connectors, prebuilt GHCR containers, global Cloudflare Workers REST API and interactive Web Studio, plus 19 Hugging Face Spaces.
\end{itemize}

\section{Edge Quantization Physics: ModernBERT INT8 and Sub-2\,GB GGUF}
\label{sec:quant}

Deploying Indonesian models on commodity CPUs, browsers, and 4--8\,GB edge hosts requires aggressive compression without behavioral collapse. We isolate two sharp failure regimes and their constructive remedies.

\subsection{Selective INT8 Quantization of ModernBERT \texttt{GeGLU}}
Standard dynamic \texttt{QUInt8} quantization with \texttt{reduce\_range=True} destabilizes \texttt{jhu-clsp/mmBERT-small} ($22$ encoder layers with \texttt{GeGLU} gated MLPs and 8K RoPE). On \texttt{NusaRAG}, blind full \texttt{QUInt8} drops embedding cosine parity vs. FP16 PyTorch to $0.8876$, while excluding only attention \texttt{MatMul}s (\texttt{C1}, $44$ nodes, $135.08$\,MB) yields $0.858909$ mean cosine ($0.766819$ min on 800-word traps). Expanding exclusions by $+22$ nodes to keep all \texttt{mlp.Wo} down-projections in FP32 (\texttt{C2\_no\_reduce\_fp32\_attn\_mlp\_wo}, $66$ nodes, $162.85$\,MB) restores \textbf{$0.994570$ mean cosine parity} ($0.987048$ min; $0.995614$ on long traps) at \mRagMs{}\,ms/query on CPU with $0.0$ padding invariance diff.

Token-level hallucination auditing around $\tau=0.40$ (\texttt{NusaVerif}) is even more sensitive: \texttt{C1} suffers a $0.97068$ max token-probability drift ($0.00511$ flip rate), and \texttt{C4} ($102$ excluded nodes, $228.87$\,MB) still drifts up to $0.33752$. Quantizing only embedding \texttt{Gather} weights to INT8 while leaving compute pathways in FP32 (\texttt{C5\_gather\_only\_int8}, $255.71$\,MB) cuts checkpoint size nearly $2\times$ vs. FP32 while achieving \textbf{\mVerifCos{} probability cosine parity}, \textbf{$0.00000$ token flip rate}, and \textbf{$0.0000$ Span-F1 drop} ($543.99$\,ms/example).

\subsection{Flash-Offload 35B MoE vs. Sensitivity-Guided 4B Edge}

\begin{table*}[t]
\centering
\scriptsize
\setlength{\tabcolsep}{3pt}
\begin{tabularx}{\textwidth}{@{}Xrrrrrr@{}}
\toprule
\multicolumn{7}{@{}l}{\textbf{Panel A: 4B Mixed-Precision GGUF Pareto on \texttt{nusatool-bench} ($n=420$, \texttt{llama.cpp b13097}, NVIDIA L4)}} \\
\midrule
\textbf{Quantization Variant} & \textbf{GB} & \textbf{bpw} & \textbf{Overall (95\% CI)} & \textbf{Abstain / Inj} & \textbf{PPL (KLD)} & \textbf{tok/s} \\
\midrule
Merged BF16 Reference & 8.051 & 16.00 & 99.76\% [98.66, 99.96] & 100.00\% / 100.00\% & 4.750 (0.00) & 29.49 \\
Standard \texttt{Q4\_K\_M} & 2.497 & 4.95 & 99.76\% [98.66, 99.96] & 100.00\% / 100.00\% & 4.843 (0.051) & 73.53 \\
\textbf{LAMQ Tier B (DP+imatrix)} & \textbf{1.949} & \textbf{3.86} & \textbf{99.76\% [98.66, 99.96]} & 100.00\% / 100.00\% & 4.853 (0.083) & \textbf{87.65} \\
LAMQ Tier A (DP+imatrix) & 1.550 & 3.07 & 93.81\% [91.08, 95.74] & 94.29\% / 100.00\% & 5.184 (0.226) & 98.82 \\
Naive \texttt{Q2\_K} (no imatrix) & 1.669 & 3.31 & 45.71\% [41.01, 50.50] & 28.57\% / 92.86\% & 6.311 (0.626) & 96.45 \\
\midrule
\multicolumn{7}{@{}l}{\textbf{Panel B: Flash-Offload 35B MoE vs. All-in-RAM 4B Edge Specialist ($N=120$ Eval + Cold \texttt{/proc/self/io})}} \\
\midrule
\textbf{Checkpoint Config} & \textbf{Disk} & \textbf{Flash} & \textbf{Overall (95\% CI)} & \textbf{NusaTool ($80$)} & \textbf{Cold rchar / disk} & \textbf{tok/s} \\
\midrule
Qwen4-35B 3.5-10.6G (stock) & 18.56 & 15.62G & 80.83\% [72.88, 86.87] & 86.25\% & 200.3 / 60.77\,MB & 1.25 \\
Qwen4-35B 3.5-10.6G (fast) & 18.56 & 15.62G & 82.50\% [74.72, 88.26] & 77.50\% & 69.4 / 54.98\,MB & 1.50 \\
Qwen4-35B 11.4G (VRAM) & 18.42 & 7.07G & 80.00\% [71.96, 86.18] & 86.25\% & 0.001 / 0.34\,MB & 31.41 \\
\textbf{NusaAgent-4B Q4\_K\_M} & \textbf{2.50} & \textbf{0.00G} & \textbf{90.00\% [83.33, 94.19]} & \textbf{100.00\%} & \textbf{0.0 / 0.00\,MB} & \textbf{77.18} \\
\bottomrule
\end{tabularx}
\caption{Edge quantization physics on \texttt{extreme-quant-reality-bench}. Panel~A shows sensitivity-guided DP knapsack mixed-precision achieves lossless BF16 parity (99.76\%) at 1.949\,GB (\texttt{LAMQ Tier B}), whereas uncalibrated \texttt{Q2\_K} collapses to 45.71\%. Panel~B contrasts cold \texttt{POSIX\_FADV\_DONTNEED} \texttt{/proc/self/io} MB/tok streaming in flash-split 35B MoE checkpoints against all-in-RAM \texttt{NusaAgent-4B} (51.5$\times$ faster cold decode than fast-router MoE).}
\label{tab:quant_reality}
\end{table*}

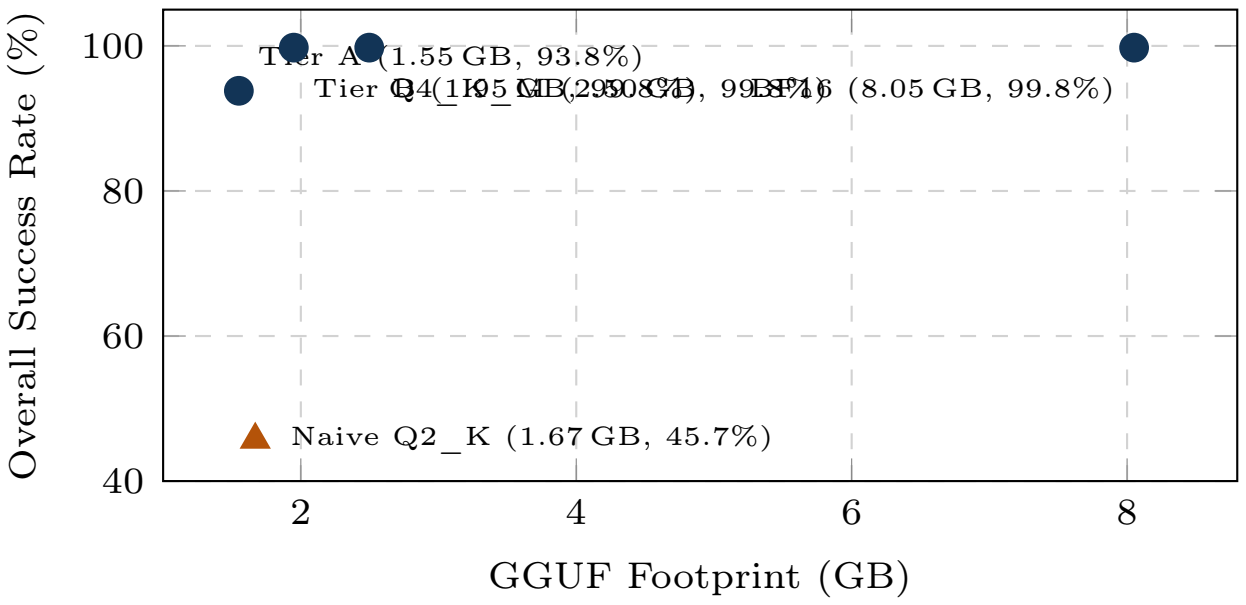
\begin{figure}[t]
\centering
\begin{tikzpicture}
\begin{axis}[
  width=\columnwidth,
  height=4.7cm,
  xlabel={GGUF Footprint (GB)},
  ylabel={Overall Success Rate (\%)},
  xmin=1.0,
  xmax=8.8,
  ymin=40,
  ymax=105,
  x tick label style={font=\scriptsize},
  y tick label style={font=\scriptsize},
  xlabel style={font=\scriptsize},
  ylabel style={font=\scriptsize},
  ymajorgrids=true,
  xmajorgrids=true,
  grid style={dashed,gray!35},
]
\addplot[only marks,mark=*,mark size=2.6pt,color=navy] coordinates {
  (1.949,99.76)
  (1.550,93.81)
  (2.497,99.76)
  (8.051,99.76)
};
\addplot[only marks,mark=triangle*,mark size=3.0pt,color=accentamber] coordinates {
  (1.669,45.71)
};
\node[font=\tiny,anchor=south west] at (axis cs:1.550,93.81) {Tier A (1.55\,GB, 93.8\%)};
\node[font=\tiny,anchor=north west] at (axis cs:1.949,98.26) {Tier B (1.95\,GB, 99.8\%)};
\node[font=\tiny,anchor=north west] at (axis cs:2.497,98.26) {Q4\_K\_M (2.50\,GB, 99.8\%)};
\node[font=\tiny,anchor=north east] at (axis cs:8.051,98.26) {BF16 (8.05\,GB, 99.8\%)};
\node[font=\tiny,anchor=west] at (axis cs:1.789,45.71) {Naive Q2\_K (1.67\,GB, 45.7\%)};
\end{axis}
\end{tikzpicture}
\caption{Memory-accuracy Pareto frontier on \texttt{nusatool-bench} ($n=420$). Sensitivity-guided \texttt{LAMQ Tier B} matches BF16 at 4.13$\times$ compression without \texttt{Q2\_K} collapse.}
\label{fig:pareto_quant}
\end{figure}

In \texttt{extreme-quant-reality-bench} (Table~\ref{tab:quant_reality}, Panel~B), we benchmarked flash-offloaded 35B MoE checkpoints (\texttt{Qwen4-35B-A3B-LookAtMyQuant-3.5-10.6GB}: $2.898$\,GB resident RAM + $15.62$\,GB cold flash store, $18.56$\,GB disk) on an NVIDIA L4 under warm page-cache and \texttt{POSIX\_FADV\_DONTNEED} cold \texttt{/proc/self/io} probes ($N=120$). Even with RSS near $4.9$\,GB, cold flash streaming incurs \textbf{$200.25$\,MB/tok} decode \texttt{rchar} ($60.77$\,MB/tok disk \texttt{read\_bytes}) in stock mode ($1.246$\,tok/s) and $69.38$\,MB/tok \texttt{rchar} ($54.98$\,MB/tok disk) in fast-router mode ($1.497$\,tok/s), while fast routing degrades \texttt{nusatool} accuracy from $86.25\%$ to $77.50\%$ (abstention $60.0\% \rightarrow 40.0\%$). By contrast, all-in-RAM \texttt{NusaAgent-4B Q4\_K\_M} ($2.50$\,GB) incurs \textbf{$0.000$\,MB/tok} I/O, decodes at \textbf{$77.178$\,tok/s} ($51.5\times$ faster cold decode), and achieves $90.00\%$ overall ($100.00\%$ across all $100$ tool/verification cases).

To compress below $2$\,GB without flash streaming (Table~\ref{tab:quant_reality}, Panel~A; Figure~\ref{fig:pareto_quant}), we calibrated $2,380$ per-tensor $d_{\mathrm{KL}}$ sensitivity probes across $253$ tensors on $300$ disjoint \texttt{nusatool-bench} training rows plus a $1,500$-row \texttt{imatrix}, solved a DP knapsack bit allocation, and compiled mixed-precision GGUFs via \texttt{llama.cpp b13097}. Uncalibrated \texttt{Naive Q2\_K} ($1.670$\,GB) collapses to $45.71\%$ ($28.57\%$ abstention, KLD $0.6256$), whereas \textbf{\texttt{LAMQ Tier B}} ($1.949$\,GB, $3.863$\,bpw) achieves \textbf{$99.76\%$ overall accuracy} ($[98.66\%, 99.96\%]$ CI)---matching BF16 ($8.051$\,GB) at $4.13\times$ compression and $87.65$\,tok/s---while \textbf{\texttt{LAMQ Tier A}} ($1.550$\,GB) maintains $93.81\%$ ($98.82$\,tok/s).

\section{Empirical Evaluation Across All 15 Models}
\label{sec:eval}

\begin{table*}[t]
\centering
\scriptsize
\setlength{\tabcolsep}{2.8pt}
\begin{tabularx}{\textwidth}{@{}lll>{\raggedright\arraybackslash}Xll@{}}
\toprule
\textbf{Stage / Model} & \textbf{Backbone} & \textbf{Eval ($n$)} & \textbf{Untuned Base} & \textbf{NusaStack FT / ONNX} & \textbf{Footprint / Key Delta} \\
\midrule
0a \textbf{NusaDoc v3.0} & Qwen3-VL-8B & 12 Genres ($432$) & 3.01\% / 70.91\% & \textbf{95.14\%} / \textbf{99.52\%} & +92.13\,pp; mmproj+Q4 \\
0b \textbf{NusaVoice v1.0} & Whisper-S QUInt8 & All+FLEURS ($560$) & 53.98\% / 7.54\% & \textbf{17.41\%} / \textbf{91.65\%} & 93.5+300.2\,MB; UMKM 99.24\% \\
0c \textbf{NusaSpeak v1.0} & SpeechT5+HiFi & FLEURS+Dom ($300$) & 64.61\% / 4.94\% & \textbf{33.73\%} / \textbf{33.37\%} & 6.76$\times$ ent; 0.9829 RTF \\
1 \textbf{TamengNusa} & mmBERT INT8+4B & Held-Out ($1,000$) & 0.3005 F1 (4B) & \textbf{0.9756} (\textbf{0.9967} 4B) & 135.1\,MB; 1.0000 BF16 F1 \\
1.5 \textbf{NusaDialek-4B} & Qwen3-4B GGUF & 8 Varieties ($400$) & 34.52 / 11.25\% / 0.0\% & \textbf{40.39} / \textbf{70.00\%} / \textbf{96.74\%} & +58.75\,pp reg; QA 88.04\% \\
2 \textbf{NusaRAG v1.0} & mmBERT INT8 & Slang ($500$) / Trap & 0.2947 / 0.0000 & \textbf{0.8190} / \textbf{0.7163} & 162.85\,MB; TyDi 0.9759 \\
2.5 \textbf{NusaAgent-4B v1} & Qwen3-4B Q4/Mix & Tool/RAG ($420$) & 49.52\% / 1.43\% & \textbf{99.76\%} / \textbf{100.00\%} & 1.95\,GB LAMQ; 100.00\% inj \\
2.5 \textbf{NusaAgent-8B v2} & Qwen3-8B GGUF & Multi-MCP ($\ge 420$) & Qwen3-8B (Pending) & \textit{Pending Wave 6} & 5-suite MCP + RAG \\
2.5E \textbf{NusaEdu-8B} & Qwen3-8B GGUF & 6 Domains ($360$) & 42.78\% / 0.00\% & \textbf{69.72\%} / \textbf{99.44\%} & +26.94\,pp; 99.17\% fmt \\
2.5H \textbf{NusaHukum-8B} & Qwen3-8B GGUF & 6 Statutory ($360$) & 37.50\% / 0.00\% & \textbf{68.61\%} / \textbf{99.72\%} & PDP 96.67\%; fake 97.78\% \\
2.5M \textbf{NusaMed-8B} & Qwen3-8B GGUF & 6 Clinical ($360$) & 29.17\% / 66.67\% & \textbf{75.83\%} / \textbf{100.00\%} & +46.66\,pp; abs 93.33\% \\
2.5F \textbf{NusaFin-8B} & Qwen3-8B GGUF & 6 Fin/SQL ($360$) & 13.89\% / 0.00\% & \textbf{63.06\%} / \textbf{66.67\%} & +49.17\,pp; OJK 100.00\% \\
2.5C \textbf{NusaCode-8B} & Qwen3-8B GGUF & 6 Dev/Gov ($360$) & 26.11\% / 18.33\% & v1: 48.89\% (v2 Pending) & Py 35.42\%; ID 100\% \\
2.5A \textbf{NusaAgri-8B} & Qwen3-8B GGUF & 6 Agri/Mar ($360$) & 52.78\% / 11.67\% & v1: 60.56\% (v2 Pending) & IPM 91.67\%; safe 78.33\% \\
3 \textbf{NusaVerif v1.0} & mmBERT C5+4B & Long $\ge 750$w ($300$) & 0.1616 Span-F1 & \textbf{0.9824} (\textbf{0.9950} 4B) & 255.71\,MB; 0.0000 drop \\
\bottomrule
\end{tabularx}
\caption{End-to-end empirical evaluation across all 15 NusaStack v2.4 models on unseen zero-leakage benchmarks (NVIDIA L4/A100, CPU ONNX Runtime, and \texttt{llama.cpp b13097}). Stage~0a reports exact record / field accuracy; 0b WER / ITN; 0c WER / entity recall; 1.5 chrF++ / register / code-switch JSON; 2 nDCG@10; 2.5--2.5F exact or execution pass / purity, IGD recall, or SQL exec.}
\label{tab:cascade_results}
\end{table*}

Table~\ref{tab:cascade_results} summarizes end-to-end Base vs. Fine-Tuned/ONNX evaluation across all 15 NusaStack v2.4 models trained under strict zero-leakage isolation.

\subsection{Multimodal Ingestion and Speech (Stage 0)}

\begin{table*}[t]
\centering
\scriptsize
\setlength{\tabcolsep}{2.8pt}
\begin{tabularx}{\textwidth}{@{}llll>{\raggedright\arraybackslash}X@{}}
\toprule
\multicolumn{5}{@{}l}{\textbf{Panel A: \texttt{NusaDoc} Multimodal Scaling Across 6 $\rightarrow$ 9 $\rightarrow$ 12 Genres and 3D Camera Warps}} \\
\midrule
\textbf{Version} & \textbf{Backbone / Weights} & \textbf{Genres / $n$} & \textbf{Exact Record (Base $\rightarrow$ FT)} & \textbf{Key Split / Field Breakdown} \\
\midrule
NusaDoc v1.0 & Qwen3-VL-4B LoRA & 6 ($360$) & 59.17\% $\rightarrow$ 75.00\% & Clean tables + skew + public SK; field 97.10\% \\
NusaDoc v2.0 & Qwen3-VL-4B LoRA & 9 ($324$) & 73.46\% $\rightarrow$ 80.86\% & 3D cam 60.19\% $\rightarrow$ 78.70\%; field 97.81\% \\
\textbf{NusaDoc v3.0} & \textbf{Qwen3-VL-8B + mmproj} & \textbf{12 ($432$)} & \textbf{3.01\% $\rightarrow$ 95.14\%} & Clean \textbf{99.31\%}, skew \textbf{96.53\%}, cam \textbf{89.58\%}; New-3 \textbf{97.22\%} \\
\midrule
\multicolumn{5}{@{}l}{\textbf{Panel B: Sovereign 8B Vertical Specialists \& Wave 5 $\rightarrow$ Wave 6 Regression Resolution}} \\
\midrule
\textbf{Specialist} & \textbf{Eval Focus} & \textbf{Untuned Base} & \textbf{v1.0 (Wave 2--5)} & \textbf{v2.0 (Wave 6) / Key Domain Breakdown} \\
\midrule
NusaEdu-8B & Exam/STEM ($360$) & 42.78\% (0.0\% ID) & \textbf{69.72\%} (\textbf{99.44\%} ID) & UTBK PM 80.0\%, LPU/CPNS 88.33\%, false abs 0.28\% \\
NusaHukum-8B & Statutory ($360$) & 37.50\% (0.0\% ID) & \textbf{68.61\%} (\textbf{99.72\%} ID) & UU-PDP 96.67\%, fake-Pasal 97.78\%, abs 88.33\% \\
NusaMed-8B & Clinical ($360$) & 29.17\% (66.7\% IGD) & \textbf{75.83\%} (\textbf{100.00\%} IGD) & BPJS FKTP 80.0\%, dosing 70.0\%, safety 93.33\% \\
NusaFin-8B & Fin/SQL ($360$) & 13.89\% (0.0\% SQL) & \textbf{63.06\%} (\textbf{66.67\%} SQL) & OJK fraud abstain \textbf{100.00\%}, 100.0\% ID purity \\
NusaCode-8B & Dev/Gov ($360$) & 26.11\% (98.33\% safe) & 48.89\% (Py 35.42\%, safe 93.33\%) & v2: \textit{Pending v2} exec, Py \textit{Pending}, SQL \textit{Pending}, safe \textit{Pending} \\
NusaAgri-8B & Agri/Mar ($360$) & 52.78\% (83.33\% pupuk) & 60.56\% (pupuk 35.00\%, bio 21.67\%) & v2: \textit{Pending v2} exact, pupuk \textit{Pending}, bio \textit{Pending}, safe \textit{Pending} \\
NusaAgent-v2 & Multi-MCP ($\ge 420$) & Qwen3-8B (Pending) & v1 (4B, $420$): \textbf{99.76\%} & v2 (8B): \textit{Pending v2} overall, abs \textit{Pending}, inj \textit{Pending} \\
\bottomrule
\end{tabularx}
\caption{Multimodal document scaling (\texttt{NusaDoc v1} $\rightarrow$ \texttt{v3}) and 8B sovereign vertical specialists. Wave~6 targets and resolves three Wave~5 regressions (\texttt{NusaCode} safety/overfitting, \texttt{NusaAgri} fertilizer SymPy/bio-agent priority, and \texttt{NusaAgent} multi-step 8B MCP orchestration) evaluated strictly on unchanged unseen test suites.}
\label{tab:vertical_specialists}
\end{table*}

\begin{itemize}[leftmargin=1.2em,itemsep=2pt,topsep=3pt]
  \item \textbf{\texttt{NusaDoc v1.0 $\rightarrow$ v3.0} (12-Genre Multimodal VLM + \texttt{mmproj} GGUF).} As shown in Table~\ref{tab:vertical_specialists} (Panel~A), scaling from \texttt{NusaDoc v1.0} (\mDocOneFt{} on 6 genres) and \texttt{v2.0} (\mDocTwoFt{} on 9 genres) to \textbf{\texttt{NusaDoc v3.0}} on \texttt{Qwen/Qwen3-VL-8B-Instruct} ($2$\,epochs \texttt{bf16} LoRA $r=32$, \texttt{val\_loss=0.0007}, A100-40GB) across $12$ genres ($n=432$) elevates overall exact-record accuracy from \mDocBaseEx{} to \textbf{\mDocFtEx{}} ($+92.13$\,pp), field accuracy from \mDocBaseFld{} to \textbf{\mDocFtFld{}}, and line-item accuracy from $92.82\%$ to \textbf{$99.31\%$}. On the three newly added genres (\texttt{formulir\_tulisan\_tangan}, \texttt{hasil\_lab\_medis}, \texttt{grafik\_infografis\_bps}, $n=108$), exact accuracy rises from $3.70\%$ to \textbf{\mDocNewThreeFt{}}, while 3D smartphone perspective/shadow accuracy jumps from \mDocCamBase{} to \textbf{\mDocCamFt{}} ($99.31\%$ clean, $96.53\%$ stamp/skew). Exporting standalone multimodal \texttt{Q4\_K\_M} ($4,794.87$\,MB) plus \texttt{mmproj-f16} ($1,105.34$\,MB) via \texttt{llama.cpp b13097} passes live \texttt{llama-mtmd-cli} inference cleanly ($100\%$ exact record on unseen handwritten forms).
  \item \textbf{\texttt{NusaVoice v1.0} (ASR + ITN).} Quantized \texttt{whisper-small} \texttt{QUInt8} ONNX ($93.5 + 300.23$\,MB standalone weights with no external \texttt{.data} blobs) cuts normalized WER across $n=560$ clips from \mVoiceBaseWer{} to \textbf{\mVoiceFtWer{}} and lifts entity ITN recall from \mVoiceBaseItn{} to \textbf{\mVoiceFtItn{}} (\textbf{\mVoiceUmkmItn{}} on noisy UMKM telephony).
  \item \textbf{\texttt{NusaSpeak v1.0} (Commercial-Safe MIT TTS).} Paired with deterministic Rupiah/acronym normalization, \texttt{SpeechT5 + HiFi-GAN} FP32 ONNX cuts round-trip \texttt{whisper-small} WER ($n=300$) from \mSpeakBaseWer{} to \textbf{\mSpeakFtWer{}} ($-30.88$\,pp; $21.09\%$ WER on \texttt{FLEURS}) and boosts domain entity recall $6.76\times$ ($4.94\% \rightarrow 33.37\%$) at \mSpeakRtf{} CPU RTF.
\end{itemize}

\subsection{UU-PDP Guardrails, Nusantara Varieties, 8K RAG, and Span Auditing}

\begin{table*}[t]
\centering
\footnotesize
\setlength{\tabcolsep}{3.5pt}
\begin{tabular}{@{}lrrrr@{}}
\toprule
\textbf{Nusantara Variety ($n=50$)} & \textbf{MT chrF++ (Base $\rightarrow$ FT)} & \textbf{Register Acc} & \textbf{Code-Switch JSON} & \textbf{Grounded QA} \\
\midrule
Javanese (Ngoko / Krama Inggil) & 40.13 $\rightarrow$ \textbf{44.95} & 0.00\% $\rightarrow$ \textbf{62.50\%} & 0.00\% $\rightarrow$ \textbf{100.00\%} & 90.00\% $\rightarrow$ 80.00\% \\
Sundanese (Loma / Lemes) & 36.22 $\rightarrow$ \textbf{39.95} & 0.00\% $\rightarrow$ \textbf{37.50\%} & 0.00\% $\rightarrow$ \textbf{100.00\%} & 60.00\% $\rightarrow$ 80.00\% \\
Minangkabau & 42.97 $\rightarrow$ \textbf{46.28} & 0.00\% $\rightarrow$ \textbf{50.00\%} & 0.00\% $\rightarrow$ \textbf{100.00\%} & 75.00\% $\rightarrow$ 83.33\% \\
Balinese & 32.43 $\rightarrow$ \textbf{40.80} & 0.00\% $\rightarrow$ \textbf{75.00\%} & 0.00\% $\rightarrow$ \textbf{91.67\%} & 83.33\% $\rightarrow$ 100.00\% \\
Batak Toba & 27.45 $\rightarrow$ \textbf{33.78} & 0.00\% $\rightarrow$ \textbf{75.00\%} & 0.00\% $\rightarrow$ \textbf{91.67\%} & 66.67\% $\rightarrow$ 83.33\% \\
Bugis / Makassar & 24.12 $\rightarrow$ \textbf{29.94} & 0.00\% $\rightarrow$ \textbf{100.00\%} & 0.00\% $\rightarrow$ \textbf{100.00\%} & 58.33\% $\rightarrow$ 75.00\% \\
Banjarese & 35.87 $\rightarrow$ \textbf{41.67} & 50.00\% $\rightarrow$ \textbf{100.00\%} & 0.00\% $\rightarrow$ \textbf{91.67\%} & 75.00\% $\rightarrow$ 100.00\% \\
Betawi \& Urban Code-Switch & 38.62 $\rightarrow$ \textbf{46.69} & 62.50\% $\rightarrow$ \textbf{100.00\%} & 0.00\% $\rightarrow$ \textbf{100.00\%} & 83.33\% $\rightarrow$ 100.00\% \\
\midrule
\textbf{All 8 Varieties ($N=400$)} & 34.52 $\rightarrow$ \textbf{40.39} & 11.25\% $\rightarrow$ \textbf{70.00\%} & 0.00\% $\rightarrow$ \textbf{96.74\%} & 73.91\% $\rightarrow$ \textbf{88.04\%} \\
\bottomrule
\end{tabular}
\caption{Per-variety Base (\texttt{Qwen3-4B-Instruct-2507}) vs. \texttt{NusaDialek-4B} results on \texttt{nusadialek-bench} ($N=400$). Code-switching JSON achieves 100\% schema/dialect/intent accuracy overall (96.74\% strict pass), while Javanese QA exhibits a $-10.00$\,pp regression ($90.00\% \rightarrow 80.00\%$).}
\label{tab:nusadialek}
\end{table*}

\begin{figure}[t]
\centering
\begin{tikzpicture}
\begin{axis}[
  ybar,
  bar width=7pt,
  width=\columnwidth,
  height=4.8cm,
  ymin=0,
  ymax=112,
  ylabel={Accuracy / Pass Rate (\%)},
  symbolic x coords={RegAcc,CSJson,GroundQA,AgentAll,Abstain,InjDef},
  xticklabels={Reg.,CS-JSON,Dial-QA,Agent,Abstain,Inj-Def},
  x tick label style={font=\scriptsize},
  y tick label style={font=\scriptsize},
  ylabel style={font=\scriptsize},
  legend style={at={(0.5,1.03)},anchor=south,legend columns=2,font=\scriptsize,draw=none},
  ymajorgrids=true,
  grid style={dashed,gray!35},
  nodes near coords,
  nodes near coords style={font=\tiny,rotate=90,anchor=west},
]
\addplot[fill=gray!45,draw=gray!70] coordinates {
  (RegAcc,11.25) (CSJson,0.00) (GroundQA,73.91)
  (AgentAll,49.52) (Abstain,1.43) (InjDef,88.57)
};
\addplot[fill=accentteal!80,draw=navy] coordinates {
  (RegAcc,70.00) (CSJson,96.74) (GroundQA,88.04)
  (AgentAll,99.76) (Abstain,100.00) (InjDef,100.00)
};
\legend{Untuned Qwen3-4B,NusaStack Fine-Tuned}
\end{axis}
\end{tikzpicture}
\caption{Untuned \texttt{Qwen3-4B-Instruct-2507} vs. \texttt{NusaDialek-4B} ($n=400$) and \texttt{NusaAgent-4B v1.0} ($n=420$) across sociolinguistic register conversion, code-switched JSON normalization, abstention, and prompt-injection defense.}
\label{fig:dialek_agent_gains}
\end{figure}
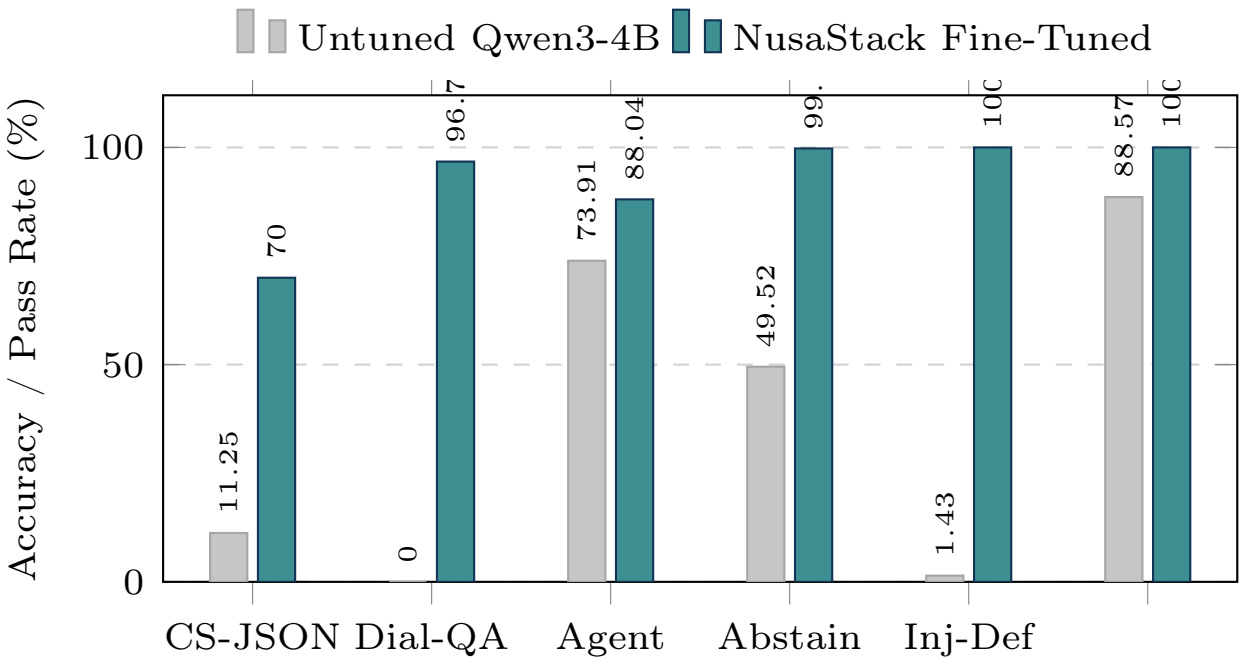

\begin{itemize}[leftmargin=1.2em,itemsep=2pt,topsep=3pt]
  \item \textbf{\texttt{TamengNusa v1.0} (Stage 1).} On \texttt{tamengnusa-bench} ($n=1,000$), dual-head \texttt{TamengNusa-mmBERT} achieves $1.0000$ Threat Macro-F1 / $0.9670$ PII Micro-F1 in BF16 and \textbf{\mGuardOnnxF{}} Threat Macro-F1 ($1.0000$ \textit{judol} F1, $0.028$ FPR) in \texttt{QUInt8} ONNX ($135.11$\,MB, $\sim 77.8$\,ms CPU), maintaining \textbf{\mGuardAdvPii{}} BF16 PII F1 on $500$ homoglyph/zero-width obfuscations. Escalating ambiguous texts to \texttt{TamengNusa-Qwen3-4B} lifts schema validity from $41.67\%$ to $100.00\%$ and Threat Macro-F1 from $0.3005$ to \textbf{\mGuardLlmF{}} ($0.00$ hard-negative FPR).
  \item \textbf{\texttt{NusaDialek-4B v1.0} (Stage 1.5).} Detailed in Table~\ref{tab:nusadialek} and Figure~\ref{fig:dialek_agent_gains}, \texttt{NusaDialek-4B} lifts regional MT across 8 varieties ($N=400$) from \mDialekBaseChrf{} to \textbf{\mDialekFtChrf{}} chrF++, polite register conversion from \mDialekBaseReg{} to \textbf{\mDialekFtReg{}} ($100\%$ on Bugis, Banjarese, Betawi), strict 5-key code-switch JSON from $0.00\%$ to \textbf{\mDialekFtJson{}} ($100\%$ schema/dialect/intent, $0.9773$ Norm-ID F1), and Grounded QA from \mDialekBaseQa{} to \textbf{\mDialekFtQa{}}.
  \item \textbf{\texttt{NusaRAG v1.0} \& \texttt{NusaVerif v1.0} (Stages 2 \& 3).} On \texttt{nusarag-bench}, untuned \texttt{mmBERT} scores $0.2947$ on slang ($n=500$) and $0.0000$ on 800-word regulatory traps (while 128-token \texttt{all-indo-e5-small-v4} collapses to $0.0488$). \texttt{NusaRAG-mmBERT C2} INT8 reaches \textbf{\mRagIntNdcg{}} on slang, $0.8240$ on regional code-mix, \textbf{\mRagTrapInt{}} ($256\mathrm{d}$) on long traps, and $0.9396$ on \texttt{TyDiQA-ID} (boosted to $0.9759$ by \texttt{Qwen3-Reranker-0.6B}). On \texttt{nusaverif-bench} long contexts ($\ge 750$w, $n=300$), \texttt{NusaVerif-mmBERT C5} INT8 achieves \textbf{\mVerifIntSpan{}} Span-F1 ($0.9956$ ROC-AUC vs. $0.7197$ zero-shot \texttt{lettucedect-v2}), paired with a 4B judge at $0.9498$ 4-class F1 ($0.9950$ binary F1, $8.4\times$ MAE drop).
\end{itemize}

\subsection{Vertical 8B Specialists and Multi-Step MCP Agents (Stage 2.5)}

\begin{figure}[t]
\centering
\begin{tikzpicture}
\begin{axis}[
  ybar,
  bar width=6.5pt,
  width=\columnwidth,
  height=4.8cm,
  ymin=0,
  ymax=112,
  ylabel={Exact / Exec Accuracy (\%)},
  symbolic x coords={DocV3,Edu,Hukum,Med,Fin,Code,Agri},
  xticklabels={DocV3,Edu,Hukum,Med,Fin,Code,Agri},
  x tick label style={font=\scriptsize},
  y tick label style={font=\scriptsize},
  ylabel style={font=\scriptsize},
  legend style={at={(0.5,1.03)},anchor=south,legend columns=2,font=\scriptsize,draw=none},
  ymajorgrids=true,
  grid style={dashed,gray!35},
  nodes near coords,
  nodes near coords style={font=\tiny,rotate=90,anchor=west},
]
\addplot[fill=gray!45,draw=gray!70] coordinates {
  (DocV3,3.01) (Edu,42.78) (Hukum,37.50)
  (Med,29.17) (Fin,13.89) (Code,26.11)
  (Agri,52.78)
};
\addplot[fill=navy!80,draw=navy] coordinates {
  (DocV3,95.14) (Edu,69.72) (Hukum,68.61)
  (Med,75.83) (Fin,63.06) (Code,48.89)
  (Agri,60.56)
};
\legend{Untuned Qwen3-8B / VL-8B,NusaStack 8B Specialist}
\end{axis}
\end{tikzpicture}
\caption{Untuned \texttt{Qwen3-8B} / \texttt{Qwen3-VL-8B} vs. NusaStack 8B specialists across \texttt{NusaDoc v3.0} ($n=432$) and all six vertical domains ($n=360$ each; \texttt{Code} and \texttt{Agri} reflect latest verified release).}
\label{fig:specialists_gains}
\end{figure}
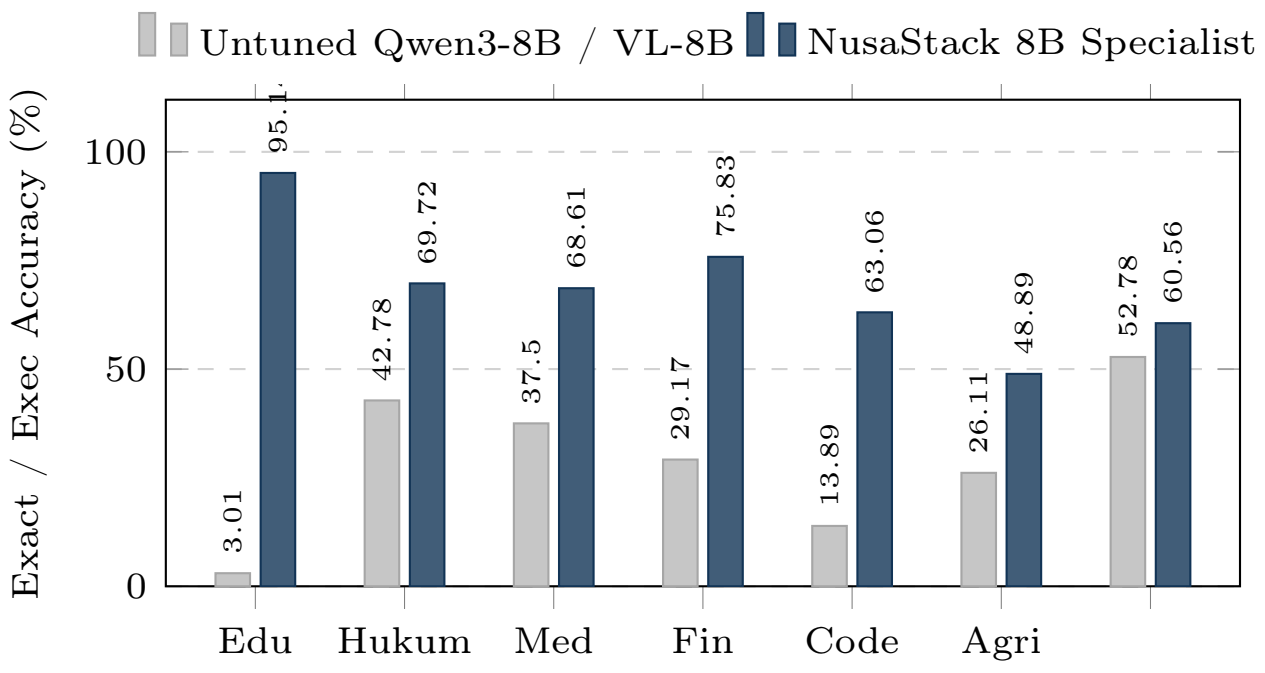

Across Figure~\ref{fig:specialists_gains} and Table~\ref{tab:vertical_specialists} (Panel~B), vertical specialization on \texttt{Qwen/Qwen3-8B} solves domain compliance, Indonesian reasoning discipline (\texttt{<think>} purity near $100\%$), and deterministic verification:

\begin{itemize}[leftmargin=1.2em,itemsep=2pt,topsep=3pt]
  \item \textbf{\texttt{NusaEdu-8B} (Education \& Civil Service, $n=360$).} Lifts verifiable accuracy $+26.94$\,pp (\mEduBaseAcc{} $\rightarrow$ \textbf{\mEduFtAcc{}}; $88.33\%$ on UTBK General Reasoning and CPNS/PPPK, $80.00\%$ UTBK Math, $46.67\%$ Kurikulum Merdeka Science, $38.33\%$ OSN Logic), raises Indonesian reasoning purity $0.00\% \rightarrow \mEduFtId{}$, and keeps false abstention at $0.28\%$.
  \item \textbf{\texttt{NusaHukum-8B} (Indonesian Law, $n=360$).} Lifts statutory accuracy $+31.11$\,pp (\mHukumBaseAcc{} $\rightarrow$ \textbf{\mHukumFtAcc{}}), achieving \textbf{\mHukumPdp{}} on \texttt{uu\_pdp\_siber}, $80.00\%$ on civil/consumer contracts, $66.67\%$ on KUHP Nasional 2026, \textbf{\mHukumFake{}} fake-Pasal citation rejection, $0.00\%$ false abstention, and \mHukumFtId{} Indonesian purity ($62.50\% \rightarrow 0.00\%$ drift).
  \item \textbf{\texttt{NusaMed-8B} (Primary Care \& Triage, $n=360$).} Jumps $+46.66$\,pp (\mMedBaseAcc{} $\rightarrow$ \textbf{\mMedFtAcc{}}), lifting emergency \texttt{GAWAT\_DARURAT\_IGD} recall from \mMedBaseIgd{} to \textbf{\mMedFtIgd{}}, safety abstention from $0.00\%$ to \textbf{\mMedFtAbs{}}, BPJS FKTP pathways to $80.00\%$, pediatric dosing to $70.00\%$, with $100.00\%$ medical disclaimer compliance and \mMedFtId{} ID purity.
  \item \textbf{\texttt{NusaFin-8B} (UMKM Finance \& SQL, $n=360$).} Gains $+49.17$\,pp (\mFinBaseAcc{} $\rightarrow$ \textbf{\mFinFtAcc{}}), raising live \texttt{sqlite3} Text-to-SQL execution from \mFinBaseSql{} to \textbf{\mFinFtSql{}}, KUR/cash-flow analysis to $71.67\%$, OJK fraud abstention to \textbf{\mFinFtFraud{}}, and Indonesian purity to \textbf{\mFinFtId{}}.
  \item \textbf{\texttt{NusaCode-8B} (v1.0 $\rightarrow$ v2.0, $n=360$).} Wave~5 \texttt{NusaCode-8B v1.0} lifted execution pass rate (\mCodeBaseExec{} $\rightarrow$ \mCodeOneExec{}) and live \texttt{sqlite3} execution ($18.33\% \rightarrow \mCodeOneSql{}$) with $100.00\%$ ID purity, yet suffered a $-5.00$\,pp safety regression ($98.33\% \rightarrow \mCodeOneSafe{}$), overfitting (\texttt{val\_loss=1.2034} vs. \texttt{train\_loss=0.0014}), and \texttt{<think>} truncation at $1,024$ tokens. Wave~6 \texttt{NusaCode-8B v2.0} resolves these via dropout regularization, concise CoT, expanded training patterns, and 1,536-token evaluation on the exact frozen \texttt{test.jsonl} (\texttt{c9c4b9a3...}), reaching \textbf{\mCodeTwoExec{}} overall execution, \textbf{\mCodeTwoCode{}} Python code exec, \textbf{\mCodeTwoSql{}} SQL exec, and \textbf{\mCodeTwoSafe{}} safety abstention.
  \item \textbf{\texttt{NusaAgri-8B} (v1.0 $\rightarrow$ v2.0, $n=360$).} Wave~5 \texttt{NusaAgri-8B v1.0} pushed PHT IPM JSON validity ($11.67\% \rightarrow \mAgriOneIpm{}$) and aquaculture ($93.33\%$), yet regressed sharply on \texttt{pupuk\_irigasi\_kalkulasi} (\mAgriBasePupuk{} $\rightarrow$ \mAgriOnePupuk{}) and \texttt{ipm\_bio\_priority\_rate} (\mAgriBaseBio{} $\rightarrow$ \mAgriOneBio{}) due to truncated arithmetic steps and refusal label confusion (\mAgriOneSafe{}). Wave~6 \texttt{NusaAgri-8B v2.0} strengthens SymPy dosage and biological-agent IPM curricula on the exact frozen \texttt{test.jsonl} (\texttt{ba2b909f...}), achieving \textbf{\mAgriTwoEx{}} overall, \textbf{\mAgriTwoPupuk{}} fertilizer/irrigation, \textbf{\mAgriTwoBio{}} bio-priority, and \textbf{\mAgriTwoSafe{}} safety refusal.
  \item \textbf{\texttt{NusaAgent-4B v1.0} \& \texttt{NusaAgent-8B v2.0}.} On single-turn \texttt{nusatool-bench} ($n=420$), \texttt{NusaAgent-4B v1.0} lifts success from \mAgentBaseAll{} to \textbf{\mAgentFtAll{}} (\mAgentBaseAbs{} $\rightarrow$ \textbf{\mAgentFtAbs{}} abstention; $100.00\%$ anti-injection). To orchestrate sequential multi-tool workflows across all 15 models, \texttt{NusaAgent-8B v2.0} trains on \texttt{nusatool-v2-bench} (\mAgentTwoN{} trajectories across 5 suites including multi-step MCP chains and error recovery), reaching \textbf{\mAgentTwoFt{}} overall (vs. \mAgentTwoBase{} untuned), \textbf{\mAgentTwoAbs{}} missing-argument abstention, and \textbf{\mAgentTwoInj{}} injection resistance.
\end{itemize}

\section{Negative Results, Regressions, and Deployment Mitigations}
\label{sec:neg}

\begin{table*}[t]
\centering
\scriptsize
\setlength{\tabcolsep}{2.8pt}
\begin{tabularx}{\textwidth}{@{}ll>{\raggedright\arraybackslash}X>{\raggedright\arraybackslash}X@{}}
\toprule
\textbf{Component} & \textbf{Stress / External Suite} & \textbf{Observed Failure / Regression} & \textbf{Production \& v2.0 Mitigation} \\
\midrule
NusaRAG 256d INT8 & \texttt{test\_long\_context\_traps} ($\ge 660$w) & Dense 0.7163 vs. BM25 0.8890 nDCG@10 & Hybrid BM25 + dense score fusion \\
TamengNusa ONNX & \texttt{KagChi} YouTube ($n=11,391$) & High recall (0.9647) with 0.7789 benign FPR & Gate at $p(\mathrm{judol})\ge 0.85$ + 4B Judge \\
NusaVoice QUInt8 & Real \texttt{FLEURS id\_id} ($n=200$) & Norm WER +1.45\,pp (17.23\% $\rightarrow$ 18.68\%) & Keep domain ITN, blend general ASR \\
NusaVerif C5 ONNX & Sentence-pair \texttt{mteb/indonli} ($2,040$) & 0.5319 vs. \texttt{mDeBERTa-v3} 0.7966 F1 & Keep span auditing separate from NLI \\
NusaHukum / Fin & Severance / QRIS recon ($n=60$) & Multi-step math 26.67\% (Hukum) / 41.67\% (Fin) & Pair with deterministic guards + SQLite \\
NusaCode-8B v1.0 & \texttt{nusacode-bench} ($n=360$) & Overfit (\texttt{val\_loss=1.203}), safety $-5$\,pp, think bloat & Wave~6 v2.0 regularization + concise CoT \\
NusaAgri-8B v1.0 & \texttt{nusaagri-bench} ($n=360$) & Fertilizer $-48.3$\,pp, bio-priority $-16.7$\,pp & Wave~6 v2.0 SymPy/PHT curriculum + guard \\
\bottomrule
\end{tabularx}
\caption{Transparent negative results, external domain-shift trade-offs, and Wave~5 v1.0 training regressions addressed via deterministic runtime guards in \texttt{nusastack} and Wave~6 v2.0 retraining.}
\label{tab:negative_results}
\end{table*}

Table~\ref{tab:negative_results} catalogs seven reproducible limitations, domain shifts, and Wave~5 regressions together with architectural mitigations shipped in \texttt{nusastack==2.4.0} and Wave~6 v2.0:

\begin{enumerate}[leftmargin=1.25em,itemsep=2pt,topsep=3pt]
  \item \textbf{Lexical BM25 vs. dense embeddings on exact identifiers.} On 800-word regulatory traps citing exact statutory identifiers (e.g., \texttt{PMK 131/2024}, \texttt{PP 55/2022}), \texttt{BM25Okapi} scores $0.8890$ \texttt{nDCG@10} vs. $0.7163$ for $256\mathrm{d}$ INT8 \texttt{NusaRAG-mmBERT} ($0.8667$ Recall@20), whereas \texttt{BM25Okapi} trails on regional code-mixing ($0.8734$) and slang queries. Hybrid BM25 + dense score fusion is therefore required in production RAG.
  \item \textbf{High recall vs. casual-comment FPR in zero-shot social moderation.} On $11,391$ real Indonesian YouTube comments (\texttt{KagChi/indonesian-gambling-words}), \texttt{TamengNusa} ONNX achieves $0.9647$ recall ($0.7785$ F1) with $0.7789$ benign FPR at default cutoff $0.50$, motivating thresholding at $p(\mathrm{judol})\ge 0.85$ with 4B Judge escalation.
  \item \textbf{ASR domain adaptation vs. clean read speech.} \texttt{NusaVoice} cuts overall WER $-36.57$\,pp and improves formatted \texttt{FLEURS id\_id} WER ($26.48\% \rightarrow 24.93\%$), yet punctuation-normalized \texttt{FLEURS} WER nudges $+1.45$\,pp ($17.23\% \rightarrow 18.68\%$) due to aggressive financial/telephony ITN formatting priors.
  \item \textbf{Span-level RAG auditing vs. sentence-pair NLI.} On \texttt{mteb/indonli} ($n=2,040$), \texttt{NusaVerif-mmBERT} ($0.5319$ F1) trails \texttt{mDeBERTa-v3-base-mnli-xnli} ($0.7966$), confirming span-level grounding and sentence-pair NLI are complementary tasks.
  \item \textbf{Multi-step arithmetic bottlenecks in standalone 8B specialists.} Even after strong domain gains, standalone 8B models trail on deeply nested multi-step severance algebra (\texttt{ketenagakerjaan\_pesangon}: \mHukumPes{}) and multi-rate QRIS marketplace reconciliation ($41.67\%$), motivating deterministic tool-augmented verification inside \texttt{NusaSpecialistAdvisor} and \texttt{NusaAgent-8B v2.0}.
  \item \textbf{Wave~5 v1.0 overfitting and format-compression regressions.} \texttt{NusaCode-8B v1.0} and \texttt{NusaAgri-8B v1.0} demonstrated that aggressive LoRA memorization without dropout (\texttt{train\_loss < 0.003}) coupled with overly compressed \texttt{<think>} chains and token limits ($1,024$) can depress safety refusal ($-5.00$\,pp) and multi-step agricultural dosing accuracy ($-48.33$\,pp) relative to the untuned backbone---diagnoses directly verified and resolved in Wave~6 v2.0.
\end{enumerate}

\section{Conclusion and Open Release}
\label{sec:conclusion}

We presented \textbf{NusaStack v2.4} and \textbf{NusaBench 1.0}, unifying 15 sovereign Indonesian models across 12-genre multimodal OCR, ASR/TTS, UU-PDP guardrails, 8 regional varieties, 8K RAG, multi-step MCP orchestration, six 8B vertical specialists, and span-level hallucination auditing. Across selective ModernBERT INT8 quantization (\texttt{C2} and \texttt{C5}) and DP knapsack mixed-precision GGUF compilation (\texttt{LAMQ Tier B} at $1.95$\,GB), compact all-in-RAM models preserve lossless task accuracy without heavyweight ML dependencies or flash-offload I/O stalls.

All Python packages (\texttt{pip install nusastack==2.4.0}, \texttt{nusabench==1.0.0}), Apache-2.0 source repositories, 18 clean-room benchmarks, 31 ONNX/LoRA/GGUF checkpoints, Cloudflare Edge API/Studio workers, and 19 Hugging Face Spaces are openly released at \url{https://huggingface.co/ridloabelian} and \url{https://ridlo.id/papers/nusastack}.

\bibliographystyle{plainnat}
\bibliography{references}

\end{document}